\pdfoutput=1 %

\documentclass[10pt,twocolumn,letterpaper]{article}

\usepackage[pagenumbers]{cvpr} %

\usepackage{microtype}

\usepackage{multirow}
\usepackage{colortbl}
\definecolor{oursrow}{HTML}{DCEBFA}   %
\definecolor{sameinput}{HTML}{F1F7FE} %
\definecolor{twosplats}{HTML}{FDF0DC} %
\definecolor{grouprow}{HTML}{F2F2F2}  %
\makeatletter
\renewcommand\paragraph{\@startsection{paragraph}{4}{\z@}{1.2ex \@plus .5ex \@minus .2ex}{-1em}{\normalfont\normalsize\bfseries}}
\makeatother
\newcommand{\method}{StatefulSplats\xspace}
\newcommand{\pre}{\textsc{pre}\xspace}
\newcommand{\post}{\textsc{post}\xspace}

\definecolor{cvprblue}{rgb}{0.21,0.49,0.74}
\usepackage[pagebackref,breaklinks,colorlinks,allcolors=cvprblue]{hyperref}

\def\confName{CVPR}
\def\confYear{2027}

\title{StatefulSplats: From Pixels to Pose for 3D Gaussian Splatting Change Detection}

\author{Matthew Strong$^{1,2}$ \qquad James Brown$^{2}$ \qquad John Paul Francis$^{2}$\\[4pt]
$^{1}$Stanford University \qquad $^{2}$Schemata Inc.\\[2pt]
{\tt\small mastro1@stanford.edu \quad james@schemata.com \quad john@schemata.com}\\[2pt]
{\small\url{https://peasant98.github.io/statefulsplats/}}
}

\begin{document}
\maketitle
\begin{abstract}
3D change detection is traditionally presented as a binary masking problem where a set of ``pre-change'' images is compared to a set of ``post-change'' images in order to visually detect 2D object-level discrepancies across a changed 3D scene. Given recent step changes in vision foundation models, agentic reasoning, and 3D Gaussian Splatting capabilities, we propose an extension of traditional change detection methods to also estimate a changed object's 4D rigid-body pose from significantly improved 2D object masks. Our method achieves SOTA across multiple change detection datasets, while also estimating multi-object 4D pose-estimation results without depth sensors, in order to deliver object-level edits that are competitive with the post-change ground truth reconstruction. Finally, we perform a proof-of-concept robot demonstration to move objects from one pose to another. Our method presents a paradigm shift for change detection to agentic, object-aware methods, improving its accuracy while also demonstrating its potential within the broader domain of dynamic scene reconstruction and understanding.

\end{abstract}

\begin{figure}[t]
  \centering
  \includegraphics[width=0.93\linewidth]{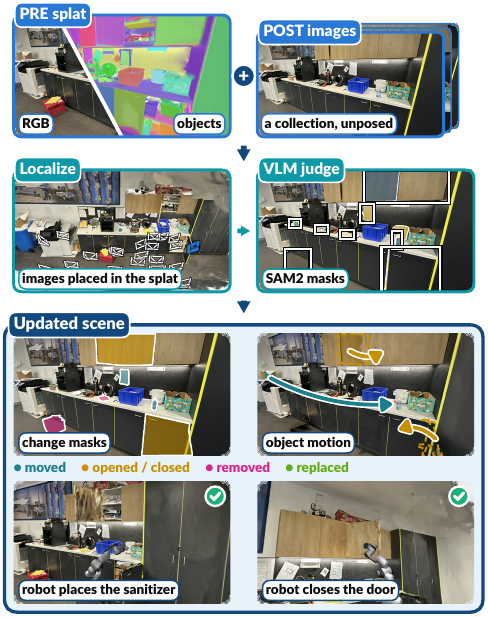}
  \caption{\textbf{From pixels to pose.} From a splat of a room before a change and a collection of unposed images after it, \method finds what changed, recovers how objects and doors moved, and updates the splat, which a simulated robot can act on.}
  \label{fig:teaser}
\end{figure}
\section{Introduction}
\label{sec:intro}

A robot that returns to a room it has mapped must know what objects have changed since it was last there. It should know what moved, what was opened or closed, and how the object(s) moved. The same need arises beyond robotics, as a static 3D capture of a facility cannot be used when equipment is moved, serviced, or updated, and a full recapture is costly. Object-level state transitions let a digital twin of a scene be updated from a new collection of images in a human, interpretable way. The problem, known as multi-view scene change detection, generally compares a pre-change scene with images taken after the change, from novel viewpoints~\cite{radke2005,mv3dcd}.

3D Gaussian Splatting (3DGS)~\cite{3dgs} presents a natural 3D representation for this task, as it represents 3D scenes in both a photorealistic and geometrically accurate way, with the ability for object-level grouping~\cite{gaussiangrouping}. Prior works have taken a splat of the pre-change scene, rendered it at a similar viewpoint of a post-change image, and then compared them directly through a combination of photometric and feature differences~\cite{mv3dcd,oscd,oscdpp,3dgscd}.

These methods suffer from two primary problems: first, photometric and feature differences are noisy, miss small objects, leak across object boundaries, and require hand-tuned settings per scene~\cite{3dgscd,clsplats}. Second, the output is only a 2D mask per image. A mask shows the pixel-level differences between images, but not which discrete objects have changed, how they changed, and where they moved, both rigid and articulated. In order to act on this change, such as a robot tidying a room, the answer to change detection must be in 3D, and object- and state-aware.

We address both of these problems with a combination of vision foundation models such as SAM2 and DINOv3~\cite{sam2,dinov3}, and multi-modal agents, which can now call tools and check their own work~\cite{react,visprog,vipergpt}.
We find that a frontier vision-language conditioned agent, given sufficient inputs and protocol, is accurate enough to be a 2D change detector itself, with awareness of object type and state. Accordingly, we present \method, which operates only on a Gaussian splat of a scene, and a collection of unposed images of the changed scene (Fig.~\ref{fig:teaser}). Our method first localizes the post-change images within the pre-change splat and provides the agent a list of object-level masks from SAM2, and the agent judges which objects changed and how in 2D. We then lift the chosen masks to 3D objects, and recover a rigid pose for each moved object, a joint for each moved part, a swap if an object is replaced, and a removal if the object is removed. These edits are applied directly to the original splat, with only a short appearance refit of the edited objects instead of retraining the scene, and we call this a \emph{3D splat state transition}, where the scene change is defined by objects instead of pixels.

\method sets a new standard on PASLCD and SceneDiff for multi-view scene change detection against existing methods. Our method shows that frontier agents alone, while performing favorably, are not as strong as  a hybrid approach. The edited splat also matches the post-change images more accurately, both in color and geometry, and its poses from color alone closely match those of a depth-based pose estimator.

In summary, our contributions are: (a) \textbf{an agentic, object-centric method for change detection in 3DGS}, built on a two-stage VLM judge; (b) \textbf{the recovery of 3D state transitions from images alone for a splat}, with rigid poses for moved objects and joints for articulated parts; (c) \textbf{an update of the splat that moves objects} with only a short appearance refit instead of retraining the scene, evaluated on held-out views; and (d) \textbf{a first demonstration of a robot reproducing benchmark changes} in simulation from our results.

\section{Related Work}
\label{sec:related}

\paragraph{Scene change detection.}

Classical change detection labels the pixel-wise difference between two aligned images~\cite{radke2005}, and CYWS~\cite{cyws} learns to detect changes between images from different camera poses. Recent work moves to 3D, comparing a before and an after reconstruction~\cite{gsdiff,gspool}, or a before reconstruction with images taken after~\cite{mv3dcd,3dgscd,oscd,oscdpp,scar3d,bayesscd}. GOLDILOCS~\cite{goldilocs} instead reconstructs both captures jointly and tracks object masks across them, zero-shot, and robots have tracked object changes with depth sensors~\cite{khronos}. PASLCD~\cite{mv3dcd} and SceneDiff~\cite{scenediff} have become the standard benchmarks. Most of these methods combine photometric and feature differences, which often miss small objects and give no crisp, object-level masks, and they stop at the 2D result: none computes \textit{how} objects moved, or their states before and after the change. Our method adds a vision-language model judge for precise change detection, and recovers the motion of the changed objects.

\paragraph{Updating 3D reconstructions after a change.}
Many recent works re-optimize a 3D reconstruction from new images~\cite{clnerf,clsplats,gaussianupdate,oscd,scar3d}, and LTGS~\cite{ltgs} adds object splats from new images while re-optimizing the background. They do not detect which regions changed, and do not handle articulated motion. Our method instead updates the splat with swaps: it removes changed objects, re-poses moved ones, and turns or slides articulated parts (Sec.~\ref{sec:exp_pose}).

\paragraph{Rigid and articulated object motion.}
Model-based 6D pose estimators such as FoundationPose~\cite{foundationpose} register a known object model to new images, usually with depth. In changing scenes, Living Scenes~\cite{livingscenes} relocalizes objects between two 3D point-cloud scans with a learned network, and 3DGS-CD~\cite{3dgscd} estimates a rigid pose for each moved object, but is tuned per scene and not for general complex scenes. \cite{real2sem2real} tracks rigid objects from RGB alone, and we find works well for a multi-object scene. Articulation methods recover a part's joint and state, but the object is provided from images~\cite{paris,artgs,screwsplat} or point clouds~\cite{ditto}, or build articulated assets from a scan, an image or a description~\cite{drawer,urdformer,articulateanything}. However, these methods operate only on individual objects, and not in a full scene, where there are multiple articulated objects. Our work recovers rigid body and articulated motion from RGB alone, both fitted by render-and-compare.

\paragraph{Vision-language models as judges and agents.}

Vision-language models (VLMs) can choose among a set of marks~\cite{som}, read coordinates off a grid~\cite{scaffold}, be a judge~\cite{mllmjudge} and can be combined with segmentation methods such as SAM~\cite{sam2,sam3} or write programs~\cite{visprog,vipergpt}, and 3D changes can also be used as language tasks for a trained 3D model~\cite{situat3dchange}.

For change detection, language models thus far have described changes or steered trained change detectors~\cite{changeagent,scd4vpr}. Instead, we use a VLM as the role of the change detector itself -- our ``judge'' first finds boxes for each change in pre- and post- change images, then picks the changed ones with provided SAM2 masks, so the options are grounded in object-level masks. This follows Perception Programs~\cite{perceptionprograms}, which find that VLMs reason better over the outputs of vision tools when they are given as compact cues rather than raw pixels.

\paragraph{Real-to-sim for robot manipulation.}

Visually and geometric 3D reconstructions are being able to be turned into simulated scenes for robots
\cite{rialto,r2r2r,real2sem2real,discoverse,drawer} to retrieved assets~\cite{acdc}. Objects, both rigid and articulated, in these simulated scenes can be manipulated by robots to train policies. Our goal is to compute object level changes in a 3D Gaussian Splatting scene, and have a mobile manipulator in a simulator update the scene.

\section{Method}
\label{sec:method}

\begin{figure*}[t]
  \centering
  \includegraphics[width=0.93\linewidth]{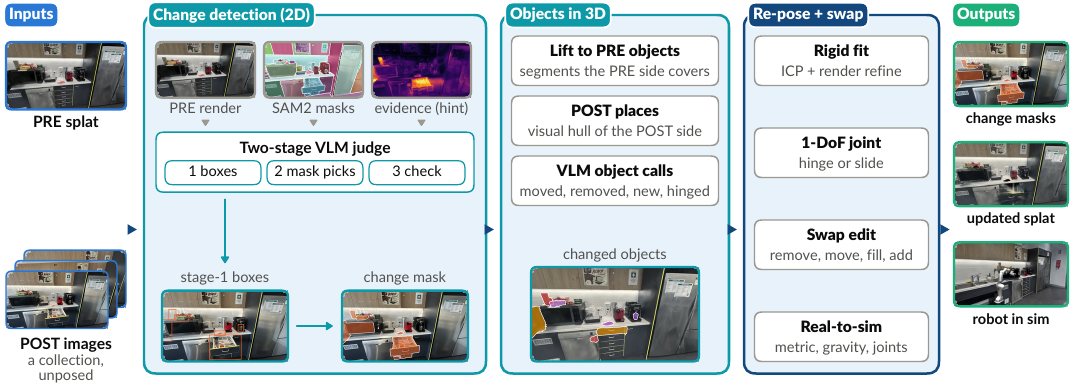}
  \caption{\textbf{\method overview.} The \post images are localized in the \pre splat; a two-stage VLM judge picks the object masks of each change; the masks are lifted to 3D objects, whose rigid poses and joints are fitted; and the splat is updated by swapping the changed objects.}
  \label{fig:overview}
\end{figure*}

We now present our method (shown in Fig.~\ref{fig:overview}), which updates a 3D Gaussian Splat from a collection of images of the changed scene. We first detect the 2D level changes from each image, then find how objects, both rigid and articulated, changed, and finally use that information to update the scene. A simulated robot manipulator is used to interact with objects in the scene and reproduce the update.

\subsection{Problem Formulation}
\label{sec:formulation}

A static scene is represented as a Gaussian Splat $\mathcal{G} = \{g_i\}$, where $\mathcal{G}$ is supervised on posed RGB images $I_j \in \mathbb{R}^{H \times W \times 3}$ with camera intrinsics
$K_j \in \mathbb{R}^{3 \times 3}$ and pose $T_j \in SE(3)$. Each Gaussian
$g_i = (\boldsymbol{\mu}_i, \mathbf{q}_i, \mathbf{s}_i, \alpha_i, \mathbf{c}_i)$ is parameterized with a mean
$\boldsymbol{\mu}_i \in \mathbb{R}^3$, rotation $\mathbf{q}_i$ (unit quaternion), scale $\mathbf{s}_i \in \mathbb{R}^3_{>0}$,
opacity $\alpha_i \in [0, 1]$ and color $\mathbf{c}_i$~\cite{3dgs}. Our pre-change splat $\mathcal{G}_{\pre}$, which we call \pre splat, is supervised on the pre-change images $\{I_{\pre}\}_{j=1}^{N}$ where the rasterized Gaussians are evaluated with a combined $\mathcal{L}_1$ and SSIM (structured similarity index measure) loss.

Over time, the scene is changed. Objects in the pre-change scene may be either moved, removed, added, replaced, or articulated. After this process, we are given post-change images,  $\{I_t\}_{j=1}^{N}$, of the changed scene. The changed scene is expressed as $\mathcal{G}_{t} = \{g_i\}$.

To derive the changed scene, our goal is to produce a sequence of three outputs:

\begin{enumerate}

    \item A binary change mask  $M_t \in \{0,1\}^{H \times W}$ for each post-change image, representing the union of every changed object relative to the pre-change scene~\cite{mv3dcd}.  
    
    \item A class $c \in \{\text{moved}, \text{ removed}, \text{ added}, \text{ replaced}, \text{ articulated}\}$ for each changed object in $\mathcal{O} = \{o_i\}$. For each $o_i \in c_{moved}$, we additionally predict a pose change $T \in SE(3)$. For each $o_i \in c_{articulated}$, we additionally predict a joint $(k, \mathbf{a}, \mathbf{p}, \theta)$, with type $k \in \{\text{hinge}, \text{slide}\}$, axis $\mathbf{a}$, a point $\mathbf{p}$ on the axis, and the value $\theta$ (an angle or a distance).

    \item An updated splat $\mathcal{G}_{t}$ representing the changed 3D scene.
    
\end{enumerate}

The method for producing each output is detailed in turn.

\subsection{Binary Change Masks}

\subsubsection{Localization and Alignment}
\label{sec:localization}

In order to detect changes, we must first align each post-change image to the pre-change splat $\mathcal{G_{\pre}}$. We can then compare before and after renders at the same pose in order to identify discrepancies. 

For unposed post-change input images, we follow the alignment method used in O-SCD~\cite{oscd}. Once per scene, XFeat~\cite{xfeat} keypoints are matched between \pre images and triangulated with their known camera poses into a sparse 3D map. Each \post image $I_t$ is then matched to the four \pre images it shares the most keypoints with. We then perform PnP over the matches to give pose $T_it$. We find that only a handful of images is enough to localize, and the process runs in only a few seconds (supplement). We then render the pre-change splat $\mathcal{G}_{\pre}$ at each post-change camera pose $(K_t, T_t)$.

\subsubsection{Mask Candidates}
\label{sec:candidates}

With successful localization and alignment, we can identify the areas of difference between the pre-change and post-change scene. While prior work identifies changes in pixel or Gaussian space, we notice that most benchmark datasets contain changes only at the object level. Accordingly, we focus our method on \textit{object-level} masks and do not solve for smaller surface changes such as cosmetic scratches and rust, even though these changes are possible.

For each aligned image pair we run the SAM2~\cite{sam2} automatic mask generator to get a list of pixel masks $\{a_k\}$ and $\{b_k\}$ for the pre-change image and post-change images respectively. We also compute multi-view evidence similar to O-SCD++~\cite{oscdpp}, but render a photometric and DINOv3~\cite{dinov3} feature residual per view instead of SAM2 features in O-SCD, and we can derive the Gaussian residuals, and then compute their average across multiple views. We then project this back to 2D per image.   In each image, the 5\% of pixels with the highest fused score are outlined in yellow on the judge's stage-1 sheet. This serves only as a hint of where to look. This is similar to work such as Perception Programs~\cite{perceptionprograms}, which provide classical vision model outputs as additional context to multi-modal agents.

\begin{figure*}[t]
  \centering
  \includegraphics[width=\linewidth]{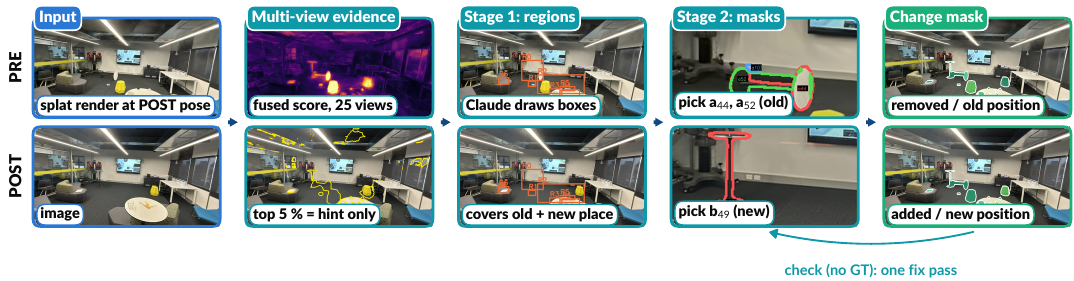}
  \caption{\textbf{Two-stage judge.} Per view, the judge boxes each change on the \pre render and the \post image, with the evidence map as a hint (stage 1), then picks the numbered object masks inside each box (stage 2). One check pass allows a single fix.}
  \label{fig:twostage}
\end{figure*}

\subsubsection{Two-Stage Judge}
\label{sec:judge}

To compose our combined binary pixel-level change mask, we employ a two-stage agentic judge (Fig.~\ref{fig:twostage}). In stage 1, the judge reads the two pre- and post-change images, side by side, and overlays two bounding boxes per changed object, including their pre-change and post-change coordinates. The judge additionally determines which class of change was made: whether the object was moved, removed, added, replaced, or articulated, while also filtering out changes representing Gaussian artifacts or differing lighting.

In stage 2, we provide each of these boxes to the judge as a zoomed-in crop, along with our mask candidates $a_k$ and $b_k$ for the pre-change and post-change images respectively. For moved, removed, replaced, or articulated objects, the judge selects a ``ghost'' mask of the object in its initial ``pre-change'' position on the post-change image. For moved, added, replaced, or articulated objects, the judge selects a mask of the object in its current ``post-change'' position on the post-change image. For non-objects such as a spill or stain, or thin objects, the judge gives a few points to extract a mask with SAM2, and this mask is used for the change. To match benchmark standards, we then compose the final change mask $M_t$ as the union of all pre-change and post-change position masks for each post-change position. As a final check, the judge renders the change masks on both the pre-change and post-change image, allowing one round of validation and refinement. 

\subsection{3D Object Motion}
\label{sec:objects}
Binary masks say which pixels have changed in 2D, but not where and how objects have moved in 3D. Our next output seeks to represent the detected changes as 3D objects. 

\subsubsection{3D Object Segmentation}

We first segment our pre-change splat with an in-house segmentation method\footnote{To be released upon acceptance.}. This method accepts a 3D splat as input and outputs a set of Gaussian clusters using 2D feature projection. The method operates similarly to works like GARField~\cite{garfield} and other SAM2 3D uplifting methods~\cite{ludvig}, but also includes multi-stage agentic looping for validation and refinement. Once we have these clusters, we consider a cluster to belong to ${O}$ if the judge has masked \>50\% of its rasterized Gaussian pixels in at least two views. 

Given our changed 3D target objects ${O}$, we then use our pre- and post-change mask pairs to estimate each 3D object's post-change position for the relevant motion classes. For each view containing the object's post-change mask, we sample points along the masked pixel rays, culling any points behind the pre-change 3D object position. Given multiple views, this process forms a visual hull region that roughly specifies where each post-change object will land.

\begin{figure*}[t]
  \centering
  \includegraphics[width=\linewidth]{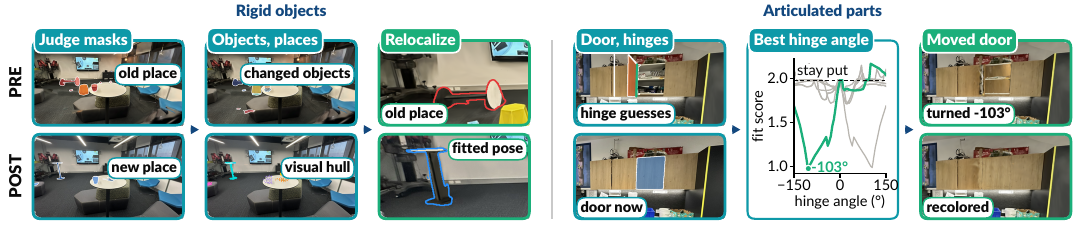}
  \caption{\textbf{Rigid objects and articulated parts.} Left: the judge's picks give the changed \pre objects and their \post places, and each object is fitted to its new place. Right: a cabinet door gets candidate hinges; the fit score (gray: other hinges) is lowest at $-103^\circ$, and the moved door is recolored from the images.}
  \label{fig:relocalize}\label{fig:articulate}
\end{figure*}

\subsubsection{Re-posing Rigid Objects}
\label{sec:rigid}

Given our 3D object's post-change visual hull, we first aim to relocalize each $o_i \in c = \text{``moved''}$ to the precise 3D position observed in the judge's chosen 2D post-change mask (Fig.~\ref{fig:relocalize}). Its motion is the pose change $T = [R \mid \mathbf{t}] \in SE(3)$ of Sec.~\ref{sec:formulation}, applied to the object's \pre Gaussians: each center $\boldsymbol{\mu}$ moves to $R\boldsymbol{\mu} + \mathbf{t}$ and each orientation is rotated by $R$. First, we initialize the pose with ICP, aligning the Gaussian centers of object $o_i$ with the 3D post-change visual hull. Then, we perform a render-and-compare tracking method~\cite{real2sem2real} that distills DINOv3 features into each object and compares each render of the estimated object position against the ground truth post-change image:
\begin{equation}
  J(T) = 1 - \mathrm{IoU}(T) + \lambda_c\, L_{\mathrm{rgb}}(T) + \lambda_f\, L_{\mathrm{dino}}(T),
  \label{eq:fit}
\end{equation}
The IoU between the post-change object silhouette and the estimated object position render is pooled over the post-change views. $L_{\mathrm{rgb}}$ is the $\mathcal{L}_1$ RGB loss, and $L_{\mathrm{dino}}$ is one minus the cosine similarity between the rendered object's DINOv3 features and the post-change image's features inside the silhouette. We run this optimization to convergence, and then the judge checks each fit, and its call decides the class: if it sees a different object at the new place (i.e., the object was replaced rather than moved), the object is not moved, and if the object did not move, it stays in place. 

\subsubsection{Articulated Parts}
\label{sec:articulated}
To estimate changes to objects $o_i \in c = \text{``articulated''}$, we fit them similarly to the above, but with one degree of freedom (Fig.~\ref{fig:articulate}).
We begin by fitting an oriented 3D box to the part's \pre Gaussians with PCA; its thinnest axis is the normal of the part's face. We then generate candidate joints: a hinge on each of the four edges of that face, and a slide along its normal. If the face stands upright, we add the same joints aligned with gravity. In our earlier judge step, we provide an additional sub-class of articulation that can be used to determine the joint type (sliding drawer vs. swinging door). Each candidate is scored with Eq.~\ref{eq:fit} over a sweep of its free value, $\theta$, and the best few are refined on their single parameter with $J(T)$. A part moves only if its best fit scores clearly better than leaving it in place. Similar to prior work in PARIS and ArtGS~\cite{paris,artgs}, we fit joints by render-and-compare, but we do it from a collection of images of a whole room on multiple objects instead of a full capture of one object.

\subsection{Splat Update}
\label{sec:update}
Because we know the motion of rigid and articulated objects from the pre to post scene, we can update the splat by executing the estimated pose swaps rather than performing a full post-change splat re-optimization (Fig.~\ref{fig:teaser}). Objects $o_i \in c = \text{``removed''}$ are removed from the splat; for each replaced or new object, we keep whichever edit best matches the fitted images (the old object recolored with the same short refit, rebuilt with MV-SAM3D, or deleted; a new object kept or dropped), objects $o_i \in c = \text{``moved''}$ are transformed by $T$, and objects $o_i \in c = \text{``articulated''}$ are moved by their joint and replaced with the refit Gaussians. For new objects, because their 3D structure is not available, we run inference with them on MV-SAM3D to get a new object splat and mesh, and reoptimize with the loss of~\cite{real2sem2real} to compute the pose.

After articulation is performed, we notice that parts which are seen open and edge-on in the \pre capture are often poorly reconstructed on the face that the \post images see due to artifacts of the pre-change Gaussian splatting process. Given this, we refit the 3D object's appearance at its new pose given the post-change views; this includes colors, opacities, sizes and small offsets of its own Gaussians, plus flat ellipsoids on the face the \pre capture never saw. This refit is short and local and only needs 500 steps of optimization on the object's own Gaussians, using only the fitted images. Similarly, in the cases where a removed rigid object leaves a hole in the scene, we fit a plane to the surrounding surface and seed them with Gaussians that are colored with LaMa inpainting~\cite{lama}. 

The rest of the splat is untouched. In our experiments, we show that our edited splat is geometrically more accurate to a trained, post-change splat than prior work, and improves the photorealism of the scene, delivering an improved splat while also validating the object-level pose change results $T$.(Sec.~\ref{sec:exp_pose}).

\subsubsection{Real-to-Sim}
\label{sec:real2sim}
For demonstration purposes, we also use the changed scene in simulation for robotic control. We first compute a rough metric scene scale from DepthAnything3~\cite{da3} and align the gravity vector with the horizontal plane. Each 3D Gaussian object is transformed into a textured MV-SAM3D~\cite{mvsam3d} mesh with a collision hull, and each articulated part becomes a rigid body with a rigged affordance on its fitted joint. 

In the simulated scene, a mobile Franka Panda~\cite{menagerie} is tasked with transforming a pre-change scene to its post-change state in MuJoCo~\cite{mujoco}. Moved objects are picked up with valid grasps on the mesh, and placed at their moved pose. Articulated objects are manipulated using primitives given either by a handle sub-segment from our in-house segmenter or, if missing, from Gaussians that SAM3~\cite{sam3} identifies as ``handle'' in the pre-change images. We plan a path to each object with A*, plan a collision-free path (using a room height field from the splat), and use damped-least squares to pick up the object. Runs are rendered back into the splat by compositing the simulated robot over the pre-change splat by depth.

\section{Experiments}
\label{sec:experiments}

\subsection{Setup}
\label{sec:impl}\label{sec:setup}
\paragraph{Implementation}

We use PGSR~\cite{pgsr} to train splats, DINOv3~\cite{dinov3} features, SAM2~\cite{sam2} object masks, and SAM3~\cite{sam3} to find handles. Our in-house segmenter is used only in the 3D stage, to split the \pre splat into objects; the 2D change masks do not use it. Our agentic judge is Claude Opus 5.5 with one fixed protocol: the same prompt and steps for every scene and benchmark, with no per-scene tuning. For SceneDiff, we register both videos jointly with structure from motion, since its \post videos often leave the \pre camera path (supplement).

\paragraph{Benchmarks and baselines}

We evaluate on PASLCD~\cite{mv3dcd} (10 scenes $\times$ two state conditions, $\sim$25 annotated \post images per instance); SceneDiff~\cite{scenediff} (20 scenes $\times$ two state conditions as pairs of videos, 17 annotated); the 3DGS-CD dataset~\cite{3dgscd} (5 tabletop scenes, scored with all \post images as inputs or at held-out views); and CL-Splats~\cite{clsplats} (5 scenes with small changes, used as O-SCD~\cite{oscd} does to score updated splats).

We compare to MV3DCD~\cite{mv3dcd}, O-SCD~\cite{oscd}, 3DGS-CD~\cite{3dgscd}, CL-Splats~\cite{clsplats} and SceneDiff~\cite{scenediff} with their own code, a re-implemented O-SCD++~\cite{oscdpp}, GS-Pool~\cite{gspool} through its released masks, and the numbers others report on PASLCD. 

\subsection{2D Change Detection Results}

On every benchmark, we compute F1 and IoU per instance and report their mean over instances.

\subsubsection{PASLCD}
\label{sec:exp_cd}
\begin{table}[t]
  \centering
  \caption{\textbf{Change detection on PASLCD} (20 instances, MV3DCD's scorer). Reported by $^\dagger$O-SCD~\cite{oscd} or $^*$GS-Diff~\cite{gsdiff} and Online Bayesian SCD~\cite{bayesscd}. anchored: \post images registered into the \pre capture, as ours; joint: posed with both captures. $^\ddagger$Threshold chosen on the test labels. Blue: a \pre splat and \post images, as \method; amber: a \pre and a \post splat input to the method.}
  \label{tab:paslcd}
  \small
  \setlength{\tabcolsep}{5pt}
  \begin{tabular}{lcc}
    \toprule
    Method & F1 $\uparrow$ & IoU $\uparrow$ \\
    \midrule
    \rowcolor{grouprow}\multicolumn{3}{l}{\emph{2D image pairs}} \\
    R-SCD$^\dagger$~\cite{rscd} & 0.199 & 0.118 \\
    CYWS-2D$^\dagger$~\cite{cyws} & 0.398 & 0.273 \\
    ZeroSCD$^\dagger$~\cite{zsscd} & 0.414 & 0.306 \\
    GeSCD$^\dagger$~\cite{gescd} & 0.611 & 0.477 \\
    \midrule
    \rowcolor{grouprow}\multicolumn{3}{l}{\emph{3D, multi-view}} \\
    \rowcolor{sameinput}SCaR-3D$^*$~\cite{scar3d} & 0.289 & 0.191 \\
    \rowcolor{sameinput}3DGS-CD$^\dagger$~\cite{3dgscd} & 0.339 & 0.209 \\
    \rowcolor{sameinput}CL-Splats$^\ddagger$~\cite{clsplats} & 0.440 & 0.299 \\
    \rowcolor{sameinput}MV3DCD~\cite{mv3dcd} & 0.623 & 0.471 \\
    \rowcolor{sameinput}O-SCD (offline)~\cite{oscd} & 0.702 & 0.558 \\
    \rowcolor{sameinput}O-SCD++~\cite{oscdpp} & 0.716 & 0.573 \\
    \rowcolor{sameinput}Online Bayesian SCD$^*$~\cite{bayesscd} & 0.789 & 0.676 \\
    \rowcolor{twosplats}GS-Diff$^*$~\cite{gsdiff} & 0.758 & 0.644 \\
    \rowcolor{twosplats}GS-Pool~\cite{gspool}, anchored & 0.828 & 0.727 \\
    \rowcolor{twosplats}GS-Pool~\cite{gspool}, joint & 0.846 & 0.751 \\
    \midrule
    \rowcolor{oursrow}\method & \textbf{0.912} & \textbf{0.846} \\
    \bottomrule
  \end{tabular}
\end{table}

\begin{figure*}[t]
  \centering
  \includegraphics[width=0.93\linewidth]{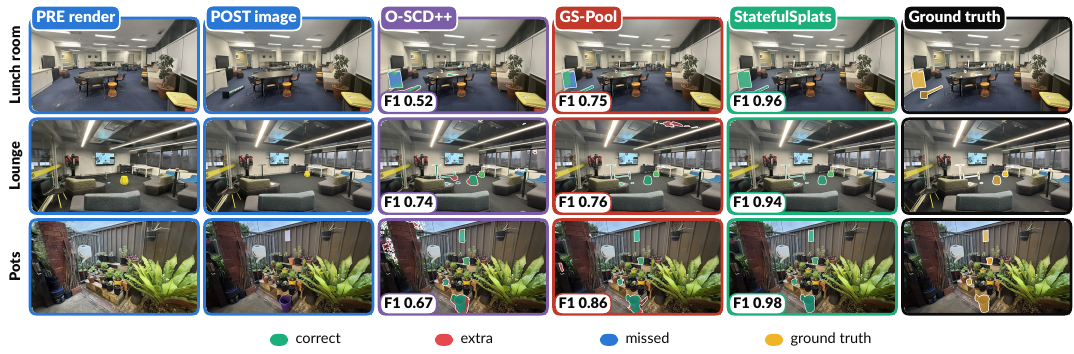}
  \caption{\textbf{Change detection on PASLCD}, with F1 per mask (green: correct, red: extra, blue: missed): three scenes where \method does well and gains most over the better baseline. Failure cases are in the supplement.}
  \label{fig:cd_qual}
\end{figure*}

Across the 20 PASLCD instances, our method performs strongest on both F1 and IoU (Tab.~\ref{tab:paslcd}). Qualitatively, we find our masks are more precise, without much pixel leakage, thanks to the candidate masks from the SAM2 object mask generation step (Fig.~\ref{fig:cd_qual}). 

\begin{table}[t]
  \centering
  \caption{\textbf{Runtime} per PASLCD instance (median minutes, one RTX 5090), after the one-time \pre reconstruction. Judge and agent times are API wall time; our judge uses 0.8M tokens per instance, the agent alone about \$3. $^\dagger$Reported by O-SCD~\cite{oscd}.}
  \label{tab:runtime}
  \small
  \setlength{\tabcolsep}{4pt}
  \begin{tabular}{llc}
    \toprule
    Method & Output & Minutes \\
    \midrule
    2D image pairs$^\dagger$ & masks & 3--7 \\
    MV3DCD~\cite{mv3dcd} & masks & 5.4 \\
    O-SCD~\cite{oscd} (online + offline) & masks & 0.4 \\
    O-SCD++~\cite{oscdpp} & masks & 0.2 \\
    Agent alone (splat + images) & masks & 24.7 \\
    \midrule
    \rowcolor{oursrow}\method, detection & masks & 12.5 \\
    \rowcolor{oursrow}\method, full & masks, poses, joints & 17.0 \\
    \bottomrule
  \end{tabular}
\end{table}

\subsubsection{Other Benchmarks}
\label{sec:exp_other}

\begin{table}[t]
  \centering
  \caption{\textbf{Change detection on SceneDiff and 3DGS-CD}. SceneDiff: the 17 labeled pairs; \method and O-SCD++ share cameras. 3DGS-CD: ``all images'' scores old and new places; ``held out'' uses views never given as input and the released labels, which mark new places only.}
  \label{tab:other_cd}
  \small
  \setlength{\tabcolsep}{4pt}
  \begin{tabular}{llcc}
    \toprule
    Benchmark & Method & F1 $\uparrow$ & IoU $\uparrow$ \\
    \midrule
    \multirow{4}{*}{SceneDiff} & O-SCD++ & 0.320 & 0.221 \\
     & Agent alone & 0.494 & 0.385 \\
     & SceneDiff~\cite{scenediff} & 0.533 & 0.470 \\
     & \cellcolor{oursrow}\method & \cellcolor{oursrow}\textbf{0.746} & \cellcolor{oursrow}\textbf{0.701} \\
    \midrule
    \multirow{3}{*}{\shortstack[l]{3DGS-CD,\\all images}} & MV3DCD & 0.634 & 0.477 \\
     & O-SCD++ & 0.655 & 0.499 \\
     & \cellcolor{oursrow}\method & \cellcolor{oursrow}\textbf{0.775} & \cellcolor{oursrow}\textbf{0.649} \\
    \midrule
    \multirow{2}{*}{\shortstack[l]{3DGS-CD,\\held out}} & 3DGS-CD~\cite{3dgscd} & \textbf{0.834} & \textbf{0.735} \\
     & \cellcolor{oursrow}\method & \cellcolor{oursrow}0.751 & \cellcolor{oursrow}0.636 \\
    \bottomrule
  \end{tabular}
\end{table}

Tab.~\ref{tab:other_cd} shows the other benchmarks. On the more challenging SceneDiff dataset, our method sets a new standard with a $>$0.2 increase in F1 over the current best. On the 3DGS-CD dataset, it leads when all \post images are inputs, but trails 3DGS-CD at the held-out views (0.751 vs.\ 0.834). There, our masks are rendered from the recovered 3D objects, so any error in an object's shape or pose becomes a mask error, while 3DGS-CD runs with settings released per scene (14 of its 18 parameters differ between scenes, showing scene-specific fine-tuning). Overall, we find that letting the judge predict both object level boxes and decide on mask-level changes scales much better than existing heuristics in other methods.

\paragraph{Runtime.}\label{sec:exp_runtime}
\method takes 12.5 minutes per instance to find changes and 17.0 minutes with object poses and joints (Tab.~\ref{tab:runtime}). Methods with the same inputs are faster but less accurate, and the most accurate others need a second, \post reconstruction.

\subsection{Ablations}
\label{sec:exp_judge}
\begin{table}[t]
  \centering
  \caption{\textbf{Judge ablation} on 5 PASLCD instances; the best baseline there, O-SCD++, scores 0.745 F1 / 0.604 IoU.}
  \label{tab:judge}
  \small
  \setlength{\tabcolsep}{3pt}
  \begin{tabular}{llcc}
    \toprule
    Model & Setup & F1 $\uparrow$ & IoU $\uparrow$ \\
    \midrule
    Claude Opus & alone & 0.784 & 0.662 \\
    GPT-6-astra & alone & 0.783 & 0.665 \\
    \midrule
    Claude Opus & protocol, no hint & 0.879 & 0.795 \\
    \rowcolor{oursrow}Claude Opus & protocol + hint (\method) & \textbf{0.901} & \textbf{0.827} \\
    GPT-6-astra & protocol + hint & 0.838 & 0.750 \\
    Claude Sonnet & protocol + hint & 0.738 & 0.615 \\
    \bottomrule
  \end{tabular}
\end{table}

Tab.~\ref{tab:judge} shows ablations on judge and its protocol, along with other models. An agent alone is given only the \pre splat and the \post images and must compute the 2D change masks, and already beats every baseline on these instances, but it needs about 25 minutes per scene and its masks are loose. For our hybrid approach, these agents with our protocol, localized images, and candidate object masks improves results on F1 and IoU by giving the agent stronger priors to work with.

We find that the judge model has a significant effect on the quality of the change detection masks. We run GPT-6-Astra and find that our protocol and inputs improve its results, but lags behind Opus. The same protocol on the smaller Claude Sonnet performs worse with our inputs than Astra and Opus do unaided, demonstrating that the quality of agent still matters.

\begin{figure*}[t]
  \centering
  \includegraphics[width=\linewidth]{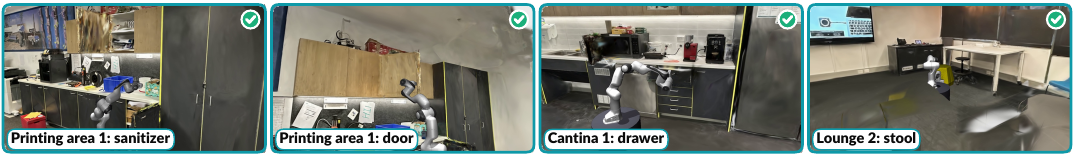}
  \caption{\textbf{Robot sessions.} A simulated mobile Panda makes the changes one after another in the updated splat.}
  \label{fig:robot}
\end{figure*}

\subsection{Updating the Splat}
\label{sec:exp_pose}
\begin{figure}[t]
  \centering
  \includegraphics[width=0.92\linewidth]{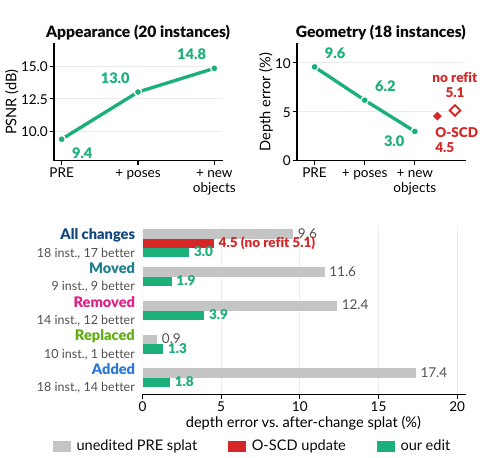}
  \caption{\textbf{Splat updates on PASLCD} at held-out views. Top: changed-pixel PSNR and depth error per edit step. Bottom: depth error by kind of change (\emph{All changes}: annotated masks; others: our detections). Red: O-SCD (hollow: no global refit).}
  \label{fig:update_quant}\label{fig:pose_ladder}\label{fig:depth_categories}
\end{figure}

\begin{figure}[t]
  \centering
  \includegraphics[width=0.92\linewidth]{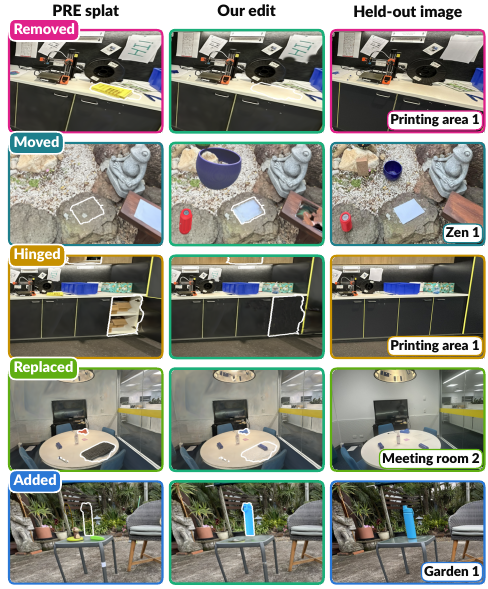}
  \caption{\textbf{Qualitative splat updates by kind of change}: the \pre splat, our edit and the held-out \post image. White outlines mark where an object stood or now is.}
  \label{fig:update_examples}
\end{figure}

\paragraph{Setup.}
On all 20 PASLCD instances, we fit \method on half of the \post images and evaluate on the other half: PSNR against those images, and depth error against a splat trained on all \post images (Fig.~\ref{fig:update_quant}).

\paragraph{Results.}
Each step of our edit improves both metrics. The final edit improves PSNR on every instance, from 9.4 to 14.8\,dB on the changed pixels, and lowers depth error from 9.6\% to 3.0\%, below O-SCD's update (4.5\%). Replaced objects gain least, since a replacement is usually a look-alike that the unedited splat already matches. Fig.~\ref{fig:update_examples} shows one example per kind of change.

\paragraph{Poses.}
We use FoundationPose~\cite{foundationpose}, a depth-based pose estimator run on the depth of the after-change splat, as a pseudo ground truth for object poses. Following its protocol, we report the recall of ADD-S below 10\% of the object size. Our poses from color alone agree with FoundationPose on 67\% of moved objects and 88\% of replaced and added objects, with a median ADD-S gap of 1.4\,cm and 0.9\,cm (78\% and 92\% within 5\,cm), using metric scale from DepthAnything3~\cite{da3} on the splat. Leaving the moved objects in place reaches 17\% (median 75.7\,cm). We exclude doors and drawers, as FoundationPose is unreliable on flat, textureless parts. For these parts, depth error at their fitted state drops from 18.3\% to 3.1\% in all 5 instances with moved parts and we do not evaluate joint parameters against ground truth.

\paragraph{Refitting.}
O-SCD instead refits the whole splat to the \post images. Such a refit improves appearance but hurts geometry. On unchanged pixels, depth error rises from 0.8\% to 6.9\% with O-SCD’s update, and to 3.0\% even when we refit our own edit. O-SCD’s geometry is also worse before its refit. Its update of the changed regions alone reaches 5.1\% depth error on the changed pixels, against 3.0\% for ours, and already raises the error on unchanged pixels to 4.7\%. Giving it our masks does not close this gap (4.9\% and 5.2\%). When appearance matters most, refitting our edit gives the best geometry of any refit (3.3\% vs.\ 4.5\%) at similar PSNR (20.4 vs.\ 20.9\,dB). Our masks also improve O-SCD’s refit on CL-Splats, from 16.97 to 19.33\,dB.

\subsection{Robot}
\label{sec:exp_robot}

As a downstream task, a simulated mobile Franka Panda drives into each scene and makes the changes, nearest first, planned open-loop (Fig.~\ref{fig:robot}). In one session per scene across the 8 PASLCD scenes with movable changes, it attempts the 20 changes its simple skills cover (pushing doors, pulling drawers, grasping and carrying, and sliding) and completes 16, each within 1.8\,cm or $5^\circ$ of the state \method fitted; this measures whether our estimates can be executed, while their accuracy is measured in Sec.~\ref{sec:exp_pose}. The other 8 need skills we leave to future work, such as standing an object up or moving it onto another support.

\section{Limitations and Future Work}
\label{sec:limitations}

In all, our method turns a Gaussian splat and a collection of \post images into 2D change masks, 3D objects with their poses and joints, and an updated splat. It improves change detection by a wide margin on multiple benchmarks, recovers accurate object poses, and lets a simulated mobile manipulator reproduce the changes.

\paragraph{Limitations.} Our method currently depends on a closed-source VLM judge, where other models are standalone. Another limitation is that it is too slow for real-time inference. These two aspects are interrelated, and future work could accomplish these more narrow tasks with fine-tuned open-weight models. Additionally, our method requires accurate localization, and does not support soft or deformable objects.

\paragraph{Future work.} The goal of this work is ultimately to push change detection to describe scene state transitions as precise 3D object-level changes, which can be useful for reconstruction and inspection, as well as low-level robot action to autonomously update a scene. We hope to extend this work to more types of objects and robustly in the real-world.
\par

{
    \small
    \bibliographystyle{ieeenat_fullname}
    \bibliography{main}
}

\clearpage
\maketitlesupplementary
\suppressfloats[t]   %

\section*{LLM Usage Statement}
LLMs are part of our method and experiments. 
Our primary change detection judge is the Claude Opus 5.5 agent, run within Claude Code (Secs.~\ref{sec:judge} and~\ref{sec:impl}). Tab.~\ref{tab:judge} also runs GPT-6 Astra from the Codex CLI, and Claude Sonnet 5.5 from Claude Code. The supplemental material uses GPT-6.2 Astra and Sol (Tab.~\ref{tab:gpt62}). The splat update also uses two pretrained generative models: MV-SAM3D~\cite{mvsam3d} to build new objects and LaMa~\cite{lama} to inpaint holes left by removed objects (Sec.~\ref{sec:update}). Besides the method, we use Claude Code to help in the writing and debugging of experiment code, baselines, evaluation, figure creation, and construction of videos. Claude is used to edit the clarity, grammar, and length of the paper. We the authors designed the method, experiments, checked citations and results, and wrote the paper.

\section{Overview}
\label{sec:supp_qual}

Each section below shows its results next to its text. We show the change masks on every PASLCD scene (Fig.~\ref{fig:cd_gallery}) and on SceneDiff (Fig.~\ref{fig:sd_gallery}), along with moved objects re-posed in the splat (Fig.~\ref{fig:moved}), more splat updates for each kind of change (Fig.~\ref{fig:update_gallery}), more articulated parts (Fig.~\ref{fig:art_gallery}), the robot (Tab.~\ref{tab:robot}), and the failure modes (Sec.~\ref{sec:supp_fail}). The galleries show views where our method does well; Figs.~\ref{fig:cd_failure} and~\ref{fig:update_failures} show where it does not.

\section{Localization}
\begin{table}[t]
  \centering
  \caption{\textbf{Localizing the \post images} in the \pre capture (XFeat + PnP), compared with structure from motion over both captures. Errors are medians per scene, then over scenes; translation in \% of the \pre camera path. Time on one RTX 5090: the one-time \pre map, then per image.}
  \label{tab:loc}
  \small
  \setlength{\tabcolsep}{3pt}
  \begin{tabular}{lcccc}
    \toprule
    Dataset & Localized & Rot. & Trans. & Time \\
    \midrule
    PASLCD & 500/500 & 0.07$^\circ$ & 0.08\% & 1.7 s + 0.03 s \\
    3DGS-CD & 89/92 & 0.19$^\circ$ & 0.46\% & 7.6 s + 0.04 s \\
    CL-Splats & 191/193 & 0.12$^\circ$ & 0.15\% & 8.2 s + 0.04 s \\
    SceneDiff$^*$ & 412/500 & 1.45$^\circ$ & 9.6\% & 3.7 s + 0.05 s \\
    \bottomrule
  \end{tabular}
  \\[2pt]{\footnotesize $^*$With 16 nearest \pre images instead of 4 (346/500 localized with 4).}
\end{table}

Following prior work, localization of the \post images takes only a few seconds per scene (in Tab.~\ref{tab:loc}). On the PASLCD, 3DGS-CD, and CL-Splats dataset, our results closely agree with structure from motion within a fraction of degree. The SceneDiff dataset is more challenging, as the \post video camera path often looks at the rooms from areas the \pre video did not go to, and we find that the \pre camera path is 33\% of the path away, unlike 4\% on PASLCD, along with blurry frames. We thus keep the SceneDiff SfM registration, and use it for other methods to isolate ours.

\section{Detection inputs, judges, rescuing the baselines}
\begin{figure*}[t]
  \centering
  \includegraphics[width=\linewidth]{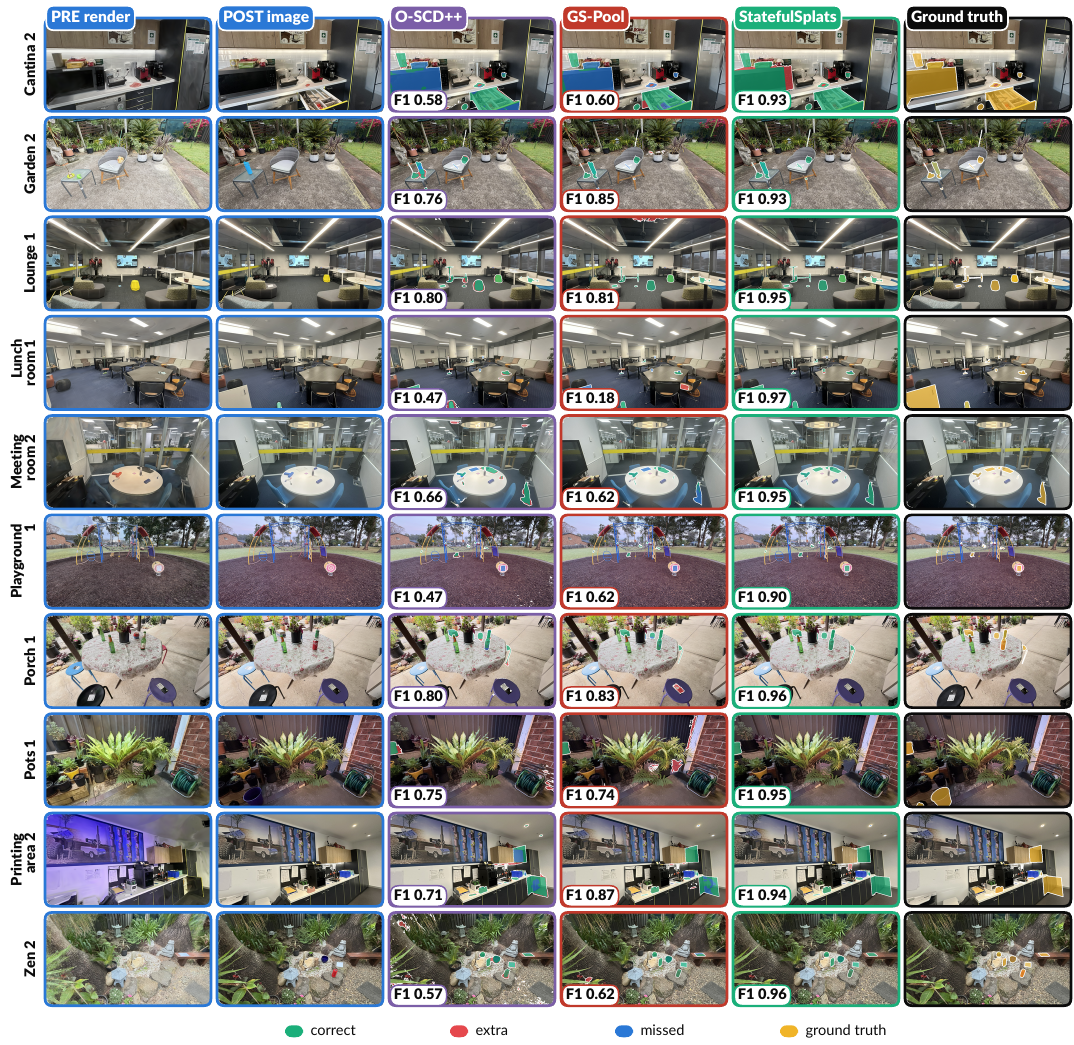}
  \caption{\textbf{Change detection on every PASLCD scene}, one view each where our method does well (failures: Fig.~\ref{fig:cd_failure}). Per-view F1 on each mask.}
  \label{fig:cd_gallery}
\end{figure*}

Fig.~\ref{fig:cd_gallery} shows our masks next to O-SCD++ and GS-Pool on one view of every PASLCD scene.

\begin{table}[t]
  \centering
  \caption{\textbf{Detection inputs} on all 20 PASLCD instances (F1).}
  \label{tab:inputs}
  \small
  \begin{tabular}{lc}
    \toprule
    Variant & F1 $\uparrow$ \\
    \midrule
    Evidence hint alone (top 5\%) & 0.508 \\
    Stage-1 boxes as the mask & 0.527 \\
    \pre-side masks only & 0.580 \\
    \post-side masks only & 0.624 \\
    No point prompts & 0.846 \\
    \rowcolor{oursrow}\method (full) & \textbf{0.912} \\
    \bottomrule
  \end{tabular}
\end{table}

We now elaborate on the agentic protocol used for StatefulSplats. Tab.~\ref{tab:judge}, in the main paper, separates the model from the protocol. Here, we add what it does not show.

\paragraph{Run-to-run variation.}
To demonstrate that our change mask detection is consistent across trials, we repeat the full method five more times on all 20 PASLCD instances, \textbf{each time with fresh judges on the same inputs}. The repeated runs lead to  0.900 $\pm$ 0.001 F1 and 0.830 $\pm$ 0.001 IoU (mean $\pm$ std over runs), slightly below the reported run.

\paragraph{Newer GPT judges.}
GPT 6.2 Astra and GPT 6.2 Sol (OpenAI), were released after our submission, but we run them through our pipeline to report results. As seen in  (Tab.~\ref{tab:gpt62}), both do better than GPT 6 Astra in Tab.~\ref{tab:judge}. The new GPT models perform comparably to Opus 5.5 on both PASLCD and SceneDiff dataset, showing that our method is agent agnostic, and still much stronger than the best baselines.

\begin{table}[t]
  \centering
  \caption{\textbf{Judge model}, same protocol; F1\,/\,IoU. 5 instances: those of Tab.~\ref{tab:judge}. Best baseline: O-SCD++ on the 5 instances, GS-Pool on all 20, SceneDiff's method on SceneDiff. GPT-6.2-sol was run on the 5 instances only.}
  \label{tab:gpt62}
  \footnotesize
  \setlength{\tabcolsep}{3pt}
  \begin{tabular}{lccc}
    \toprule
    & \multicolumn{2}{c}{PASLCD} & SceneDiff \\
    \cmidrule(lr){2-3}
    Judge & 5 instances & 20 instances & 17 pairs \\
    \midrule
    \rowcolor{oursrow}Claude Opus (ours) & \textbf{0.901}\,/\,\textbf{0.827} & \textbf{0.912}\,/\,\textbf{0.846} & 0.746\,/\,0.701 \\
    GPT-6.2-astra & \textbf{0.901}\,/\,\textbf{0.827} & 0.901\,/\,0.832 & \textbf{0.764}\,/\,\textbf{0.720} \\
    GPT-6.2-sol & 0.894\,/\,0.818 & -- & -- \\
    \rowcolor{grouprow}Best baseline & 0.745\,/\,0.604 & 0.846\,/\,0.751 & 0.533\,/\,0.470 \\
    \bottomrule
  \end{tabular}
\end{table}

\paragraph{Inputs.}

We ablate on our inputs to the pipeline in Tab.~\ref{tab:inputs}, where we remove inputs on all 20 instances. Each input alone is not sufficient for the pipeline, and we attribute the high quality and crispness to well-defined masks and the agent itself (as seen from the judge models).

\paragraph{Can the baselines be rescued?}

The baselines' masks are often in the right place, but loose. We tried five refinements of O-SCD's masks with SAM3 and DINOv3 (prompting SAM3 at the mask center, and with a box at the median DINOv3 feature). None of them beat the vanilla O-SCD (0.702 raw, 0.648 for the best refinement on 20 instances).

\begin{figure*}[t]
  \centering
  \includegraphics[width=\linewidth]{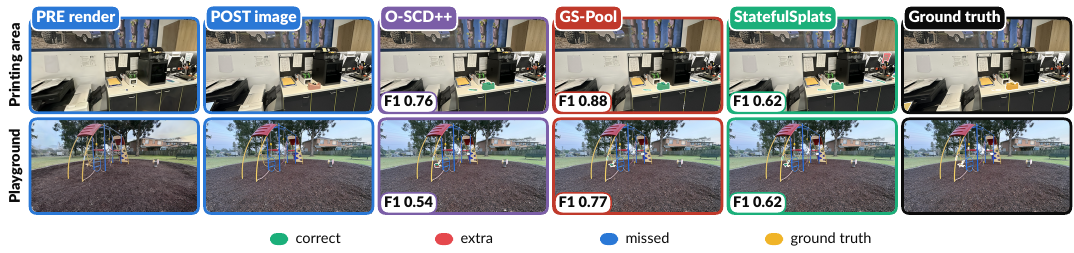}
  \caption{\textbf{Failure cases on PASLCD}: the two views where \method trails the better baseline most, with F1 per mask (green: correct, red: extra, blue: missed).}
  \label{fig:cd_failure}
\end{figure*}

\paragraph{Failure cases.}
Fig.~\ref{fig:cd_failure} shows the two PASLCD views where \method falls furthest below the better baseline (all failure modes: Sec.~\ref{sec:supp_fail}). In Printing area, the judge's box and point land beside the new tape dispenser, so SAM2 masks the printer next to it. In Playground, the changes are several small objects scattered over the play structure; \method finds some of them but misses about half of the changed pixels.

\section{3DGS-CD and SceneDiff details}
\label{sec:supp_other}
\begin{figure*}[t]
  \centering
  \includegraphics[width=\linewidth]{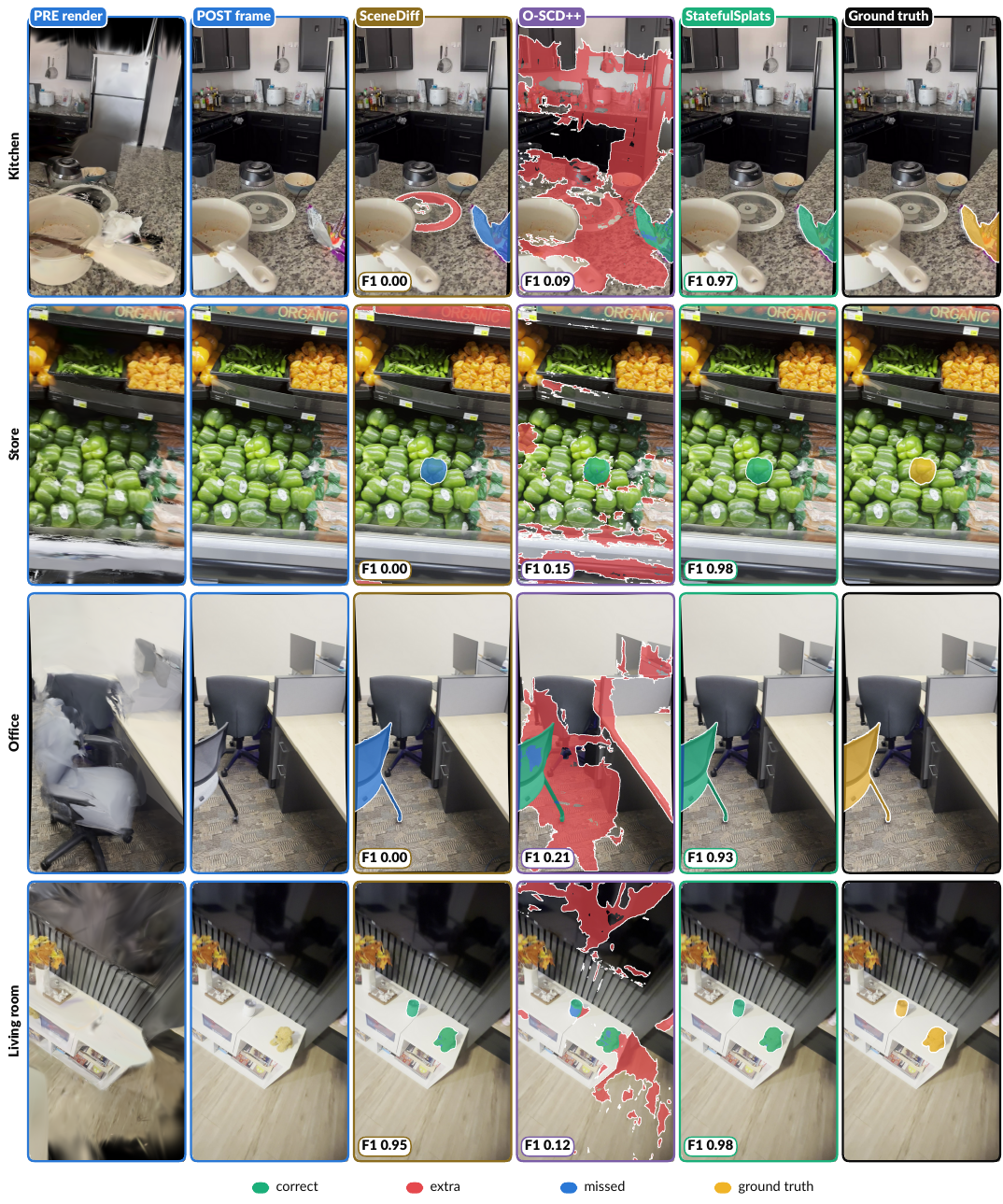}
  \caption{\textbf{Change detection on SceneDiff} \post frames, with our \pre render warped into the video frame. In the last row, SceneDiff's own method also does well.}
  \label{fig:sd_gallery}
\end{figure*}

Fig.~\ref{fig:sd_gallery} displays our masks on SceneDiff. The quantitative results are found in (Tab.~\ref{tab:other_cd}), and StatefulSplats performs the most robustly, by a large margin, across sample scenes.

\section{Object poses: examples, ablations, articulated parts}

\begin{figure*}[t]
  \centering
  \includegraphics[width=\linewidth]{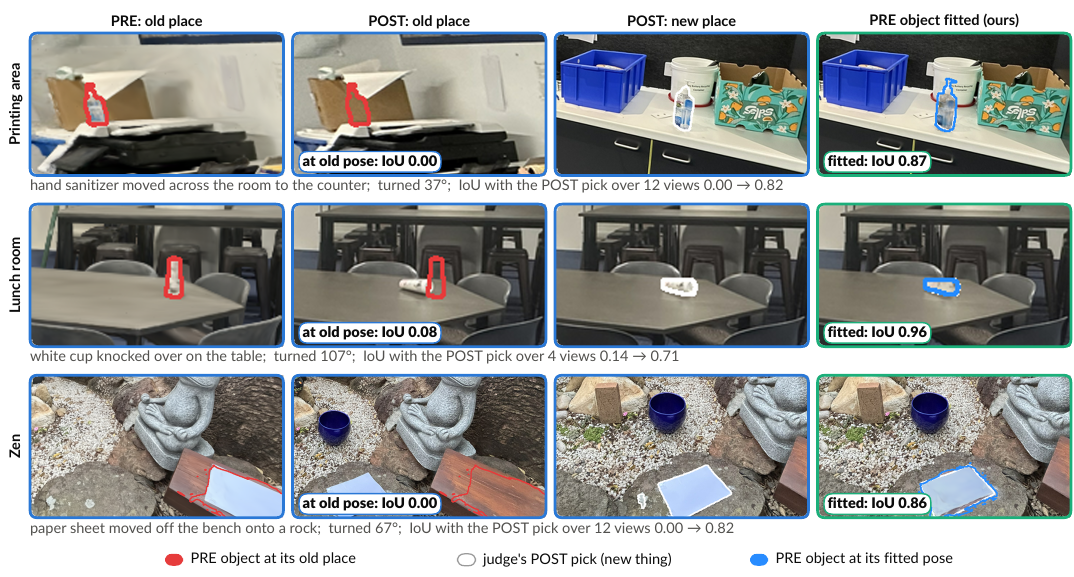}
  \caption{\textbf{Moved objects re-posed in the splat.} Left to right: the object in the \pre splat at its old place (red), the \post image there, the \post image at its new place with the judge's pick (white), and the \pre object at its fitted pose (blue) with its mask IoU against the pick. The fit is a pure SE(3) swap of the object's own Gaussians.}
  \label{fig:moved}
\end{figure*}

\begin{figure*}[t]
  \centering
  \includegraphics[width=\linewidth]{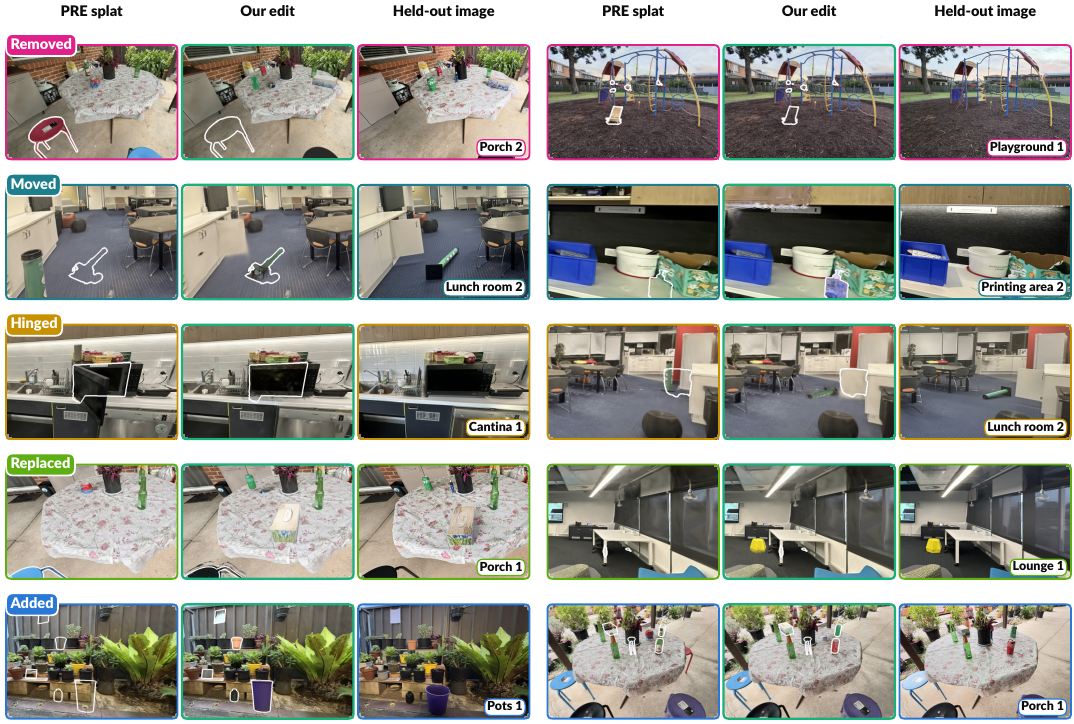}
  \caption{\textbf{More splat updates by kind of change}, at held-out views, as in Fig.~\ref{fig:update_examples}. White outlines mark where an object stood or now is.}
  \label{fig:update_gallery}
\end{figure*}

\begin{figure*}[t]
  \centering
  \includegraphics[width=\linewidth]{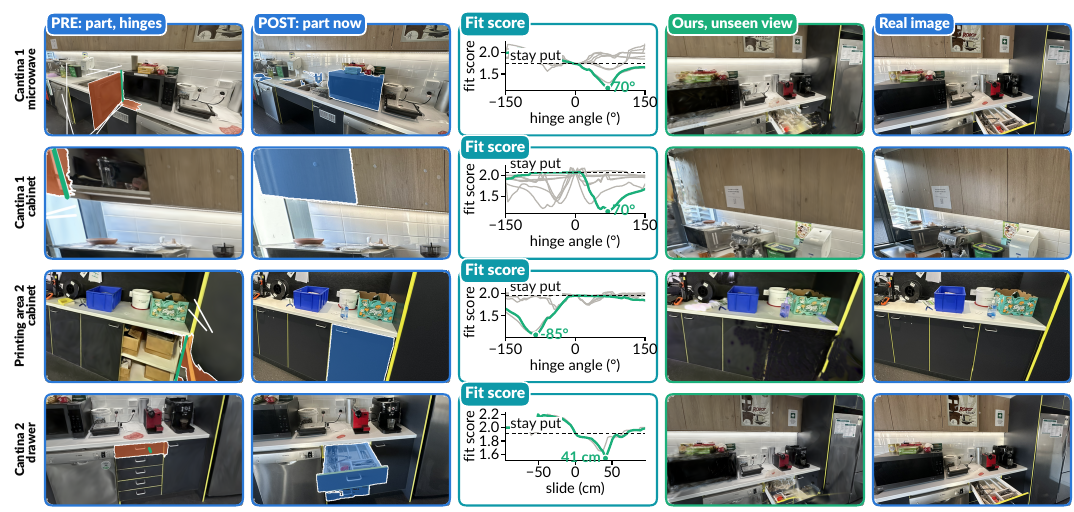}
  \caption{\textbf{More articulated parts}: the \pre part with its candidate hinges (the fitted one in green), where it is now, the fit score over the joint, and our final edit at a view the fit never saw.}
  \label{fig:art_gallery}
\end{figure*}

Fig.~\ref{fig:moved} shows moved objects re-posed in the splat, Fig.~\ref{fig:update_gallery} more updates of each kind, and Fig.~\ref{fig:art_gallery} more articulated parts. Tab.~\ref{tab:pose_baselines} compares our edit with re-optimizing the splat.

\begin{table}[t]
  \centering
  \caption{\textbf{Swap vs.\ retouch} (7 PASLCD scenes, same \pre splat). Median depth error at held-out views where objects moved, and on unchanged pixels.}
  \label{tab:pose_baselines}
  \small
  \setlength{\tabcolsep}{4pt}
  \begin{tabular}{lccc}
    \toprule
    & \multicolumn{2}{c}{Where objects moved} & Unchanged \\
    \cmidrule(lr){2-3}
    Method & \% $\downarrow$ & cm $\downarrow$ & \% $\downarrow$ \\
    \midrule
    3DGS-CD edit & 12.26 & -- & -- \\
    Unedited + refit & 3.83 & -- & -- \\
    \method + refit & 2.72 & -- & 3.07 \\
    O-SCD update (incl.\ refit) & 2.60 & 4.9 & 1.96 \\
    \rowcolor{oursrow}\method, edit only & \textbf{2.05} & \textbf{3.2} & \textbf{0.73} \\
    \bottomrule
  \end{tabular}
\end{table}

\section{Robot details}
\begin{table}[t]
  \centering
  \caption{\textbf{Robot sessions} in the 8 PASLCD scenes with movable changes (MuJoCo, mobile Panda on a 0.8\,m lift). One session per scene makes every change it can. Success: an object within 2\,cm ADD-S of its fitted pose, a part within $5^\circ$ or 2\,cm of its fitted \post state; no robot contact was deeper than 3\,mm.}
  \label{tab:robot}
  \small
  \setlength{\tabcolsep}{3pt}
  \begin{tabular}{llc}
    \toprule
    Change & Skill & Done \\
    \midrule
    Door & push on the fitted joint & 8 / 9 \\
    Drawer & pull by its handle & 2 / 2 \\
    Object, graspable & grasp and carry & 5 / 6 \\
    Object, too wide to grasp & slide on its support & 1 / 3 \\
    \midrule
    \rowcolor{oursrow}Attempted & & 16 / 20 \\
    \midrule
    Object, stood up or tipped over & no skill & 0 / 5 \\
    Object, onto another support & no skill & 0 / 2 \\
    Upturned bowl & no grasp & 0 / 1 \\
    \midrule
    \rowcolor{grouprow}All changes & & 16 / 28 \\
    \bottomrule
  \end{tabular}
\end{table}

Tab.~\ref{tab:robot} breaks down the robot sessions of Fig.~\ref{fig:robot} by kind of change; the changes it misses need skills it lacks.

\section{GS-Pool on SceneDiff and the 3DGS-CD dataset}
\label{sec:supp_gspool}
GS-Pool~\cite{gspool} releases its PASLCD masks but not its code, so we re-implemented it from the paper. The re-implementation reproduces its result: on PASLCD it comes within 0.006 F1 of the released masks (0.847). Tab.~\ref{tab:supp_gspool} reports it on SceneDiff and the 3DGS-CD dataset, with each visit reconstructed with 3DGS. GS-Pool performs around on par with SceneDiff, but still lags behind our method.

\begin{table}[h]
  \centering
  \caption{\textbf{GS-Pool, re-implemented}, F1, each benchmark's scorer. SceneDiff: the 17 pairs with labels; O-SCD++ with our cameras, as in Tab.~\ref{tab:other_cd}. 3DGS-CD held out: the released labels, which mark only where objects moved in. $^*$SceneDiff~\cite{scenediff} on SceneDiff, 3DGS-CD~\cite{3dgscd} on 3DGS-CD.}
  \label{tab:supp_gspool}
  \small
  \setlength{\tabcolsep}{3pt}
  \begin{tabular}{lccc}
    \toprule
    & & \multicolumn{2}{c}{3DGS-CD} \\
    \cmidrule(lr){3-4}
    Method & SceneDiff $\uparrow$ & all images $\uparrow$ & held out $\uparrow$ \\
    \midrule
    MV3DCD~\cite{mv3dcd} & 0.309 & 0.634 & -- \\
    O-SCD++~\cite{oscdpp} & 0.320 & 0.655 & -- \\
    Benchmark's method$^*$ & 0.533 & 0.573 & \textbf{0.834} \\
    GS-Pool~\cite{gspool}, re-impl. & 0.503 & 0.766 & 0.778 \\
    \rowcolor{oursrow}\method & \textbf{0.746} & \textbf{0.775} & 0.751 \\
    \bottomrule
  \end{tabular}
\end{table}

\section{Failure modes}
\label{sec:supp_fail}
\begin{figure*}[t]
  \centering
  \includegraphics[width=0.87\linewidth]{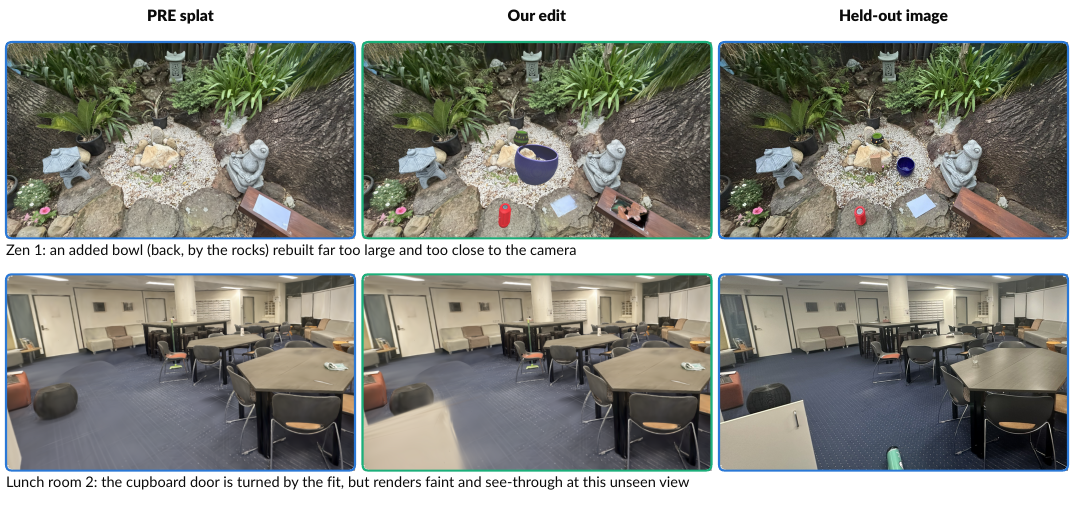}
  \caption{\textbf{Failure modes of the splat update}, at held-out views.}
  \label{fig:update_failures}
\end{figure*}

Figs.~\ref{fig:cd_failure} and~\ref{fig:update_failures} show where \method fails. Detection rarely fails outright: 70.8\% of the 500 PASLCD views reach 0.9 F1 or more, 17 fall below 0.7 and one below 0.5, and in 15 of those 17 the judge misses part of a change rather than marking an unchanged region. The update fails where the \pre capture holds no information: a replacement that looks like the old object, a door face that was never seen, and new objects whose size the images leave open.

\end{document}